\documentclass[]{interact}
\usepackage{tabularx,array}
\usepackage{placeins}
\usepackage{float}
\usepackage{textcomp}
\usepackage{xcolor}
\usepackage{natbib}
\bibpunct[, ]{(}{)}{;}{a}{}{,}

\usepackage{xurl}
\usepackage[hidelinks]{hyperref}
\begin{document}

\title{Standards-Guided Agentic AI for Work-Zone Inspection Using Connected Vehicle Data}
\author{
\name{Shixiao Liang\textsuperscript{a}, Bofeng Cao\textsuperscript{a}, Hangyu Li\textsuperscript{a}, Keshu Wu\textsuperscript{a}, Jiaxi Liu\textsuperscript{a}, Hang Zhou\textsuperscript{a}, Keke Long\textsuperscript{a,*}\thanks{\textsuperscript{*}Corresponding author. Email: \href{mailto:klong23@wisc.edu}{klong23@wisc.edu}}, Yang Zhou\textsuperscript{b}, Xiaopeng Li\textsuperscript{a}, David Noyce\textsuperscript{a}}
\affil{\textsuperscript{a}Department of Civil and Environmental Engineering, University of Wisconsin--Madison, Madison, WI 53706, USA\\ \textsuperscript{b}Zachry Department of Civil and Environmental Engineering, Texas A\&M University, College Station, TX 77843, USA}
}
\maketitle

\begin{abstract}
We develop a standards-guided agentic artificial intelligence (AI) framework for work-zone inspection using imagery and LiDAR point clouds collected by connected vehicles. The framework connects standards interpretation, evidence planning, tool execution, and traceable assessment into a general agentic harness for standards-grounded inspection across varied field settings. Using a structured knowledge graph (KG) that encodes the manual's layouts, tables, and cross-references, the agent achieved 86.7\% candidate recall, outperforming standalone keyword search by 71.1 percentage points and standalone semantic search by 60.0 percentage points. Based on real-world work zone data, the four-stage workflow assessed an average of 92.2\% of applicable checks and documented the evidence missing from the remaining checks.

\end{abstract}


\section*{1. Introduction}\label{introduction}

Work-zone safety is a persistent transportation challenge. Work zones were reported to account for more than 2\% of all fatal crashes in the United States each year since 2016 \citep{finley2023}. The burden extends beyond fatal events: a work-zone crash occurred approximately every five minutes nationwide during 2015--2019 \citep{qian2024}. Crashes also impose substantial economic losses. The Federal Highway Administration (FHWA) estimates the average economic cost of a property-damage-only crash at \$18,100 in 2024 dollars \citep{fhwa2025}. The U.S. Department of Transportation\textquotesingle s Strategic Plan for fiscal years 2026--2030 explicitly includes work-zone safety among its strategies for expanding worker protection programs under the objective of improving transportation worker safety \citep{usdot2026}. Improper sign placement, inadequate channelisation, and poor device maintenance can contribute to these safety risks \citep{atkinson2013}. Such deficiencies may also require corrective work and, if unresolved, lead to interruptions to construction operations \citep{gdot2025}. These safety and economic concerns motivate timely inspection of compliance with temporary traffic-control requirements. A practical challenge is to conduct these compliance inspections frequently enough to keep pace with changes in traffic-control layouts and device conditions.

Connected vehicles provide several sources of evidence for work-zone inspection, including telematics data, camera images, and LiDAR point clouds. Vehicle trajectories and speeds have been used to detect abnormal traffic patterns and potential crashes \citep{liang2026lane,liang2026platform}. These data can also help identify where closer inspection is warranted. For example, \citet{mekker2018} used connected vehicle speed data to locate recurring work-zone bottlenecks and then used vehicle-mounted LiDAR to measure the geometry at those locations. Their case studies identified a short segment with lane widths of 10--10.5 ft and a merging taper approximately 200 ft shorter than the MUTCD recommendation, both difficult to assess safely in heavy traffic. Camera images provide complementary evidence of device condition and placement. Commercial truck dash-camera images have supported repeated visual inspection of work-zone traffic control \citep{overall2026}, while vehicle imagery has also supported automated checks for sign tilt and occlusion \citep{dwairi2026}. The evidence needed for an inspection thus depends on the requirement at hand: checking taper length calls for a spatial measurement, whereas checking whether a sign is obscured calls for a view of the sign from approaching traffic.

Automated compliance inspection begins by identifying which requirements apply to the asset under inspection and what information is needed to assess them. In building design, researchers have linked standards to objects in building information models \citep{peng2023} and used language models to translate written requirements into executable checks \citep{madireddy2025}. Related work has examined how inspection tools can share data \citep{beach2024}, how field observations can support inspection of building operation \citep{beach2025}, and how knowledge graphs and reviewer feedback can help update inspection rules \citep{alnuzha2026}. Recent studies have also explored AI agents \citep{shi2026survey,shi2026edge} for construction-site safety monitoring, building-model compliance inspection, and work-zone inspection \citep{chan2025,markgraf2026,cao2026}. These studies provide a basis for using AI agents in inspection, but two practical questions remain when the starting point is an observed work-zone layout. First, a traffic-control manual links each layout to requirements in multiple sections, tables, and notes, and it is unclear how much following those links improves the coverage of the resulting inspection checklist. Second, even when the relevant requirements are identified, a single vehicle traversal may show the arrangement of channelizing devices while leaving their dimensions or spacing unresolved.

RQ1: How does using the structure of a traffic-control manual affect the retrieval and selection of applicable work-zone inspection requirements, compared with retrieval that does not use that structure?

RQ2: To what extent can an agentic workflow use available visual and geometric evidence to assess those requirements correctly and produce traceable inspection findings, while identifying checks that the vehicle traversal cannot support?

To address these questions, this study develops a structure-guided agentic workflow linking vehicle-collected images, LiDAR point clouds, and positioning information with temporary-traffic-control manuals and specialized analysis tools. Structure-guided retrieval-augmented generation (RAG) preserves the relationships among Typical Applications (TAs), provisions, tables, notes, and cross-references. For the selected layout, the agent extracts applicable inspection requirements from the retrieved provisions and prepares an evidence plan for each check. The agent selects tools for each requirement, uses their results to identify outstanding evidence needs, and records any unresolved inputs in the inspection report. Each conclusion is linked to its source provision and supporting evidence. Requirements that cannot be assessed remain explicit in the report, and mandatory provisions are distinguished from guidance so that reported departures retain the meaning of their sources.

The paper makes two contributions. First, it develops a standards-guided inspection workflow in which each applicable provision determines what evidence the agent must obtain before it can issue a finding. The work-zone implementation links traffic-control provisions to observations and measurements from connected vehicle data. Second, it evaluates requirement selection and evidence-supported assessment using real work-zone data, with separate measures for retrieval coverage, requirement-selection quality, assessment coverage, and judgment correctness.

\hyperref[methodology]{Section 2} presents the methodology, \hyperref[data-collection]{Section 3} describes the data collection, \hyperref[experiments]{Section 4} reports the experiments and results, and \hyperref[conclusions-and-future-work]{Section 5} concludes the paper and outlines future work.

\section*{2. Methodology}\label{methodology}

\subsection*{2.1 System Overview}\label{system-overview}

The four stages implement an agent harness for standards-based inspection. Scene context guides the search for relevant provisions. For each candidate provision, the agent determines whether it applies, identifies the observations or measurements needed to assess it, and evaluates the available evidence against the provision. Each finding links the source provision to the observations or measurements that support it. When applicability or a required input remains unresolved, the report records what is missing and leaves the check unassessed.

\begin{figure}[htbp]
\centering
\includegraphics[width=\linewidth,height=0.67\textheight,keepaspectratio]{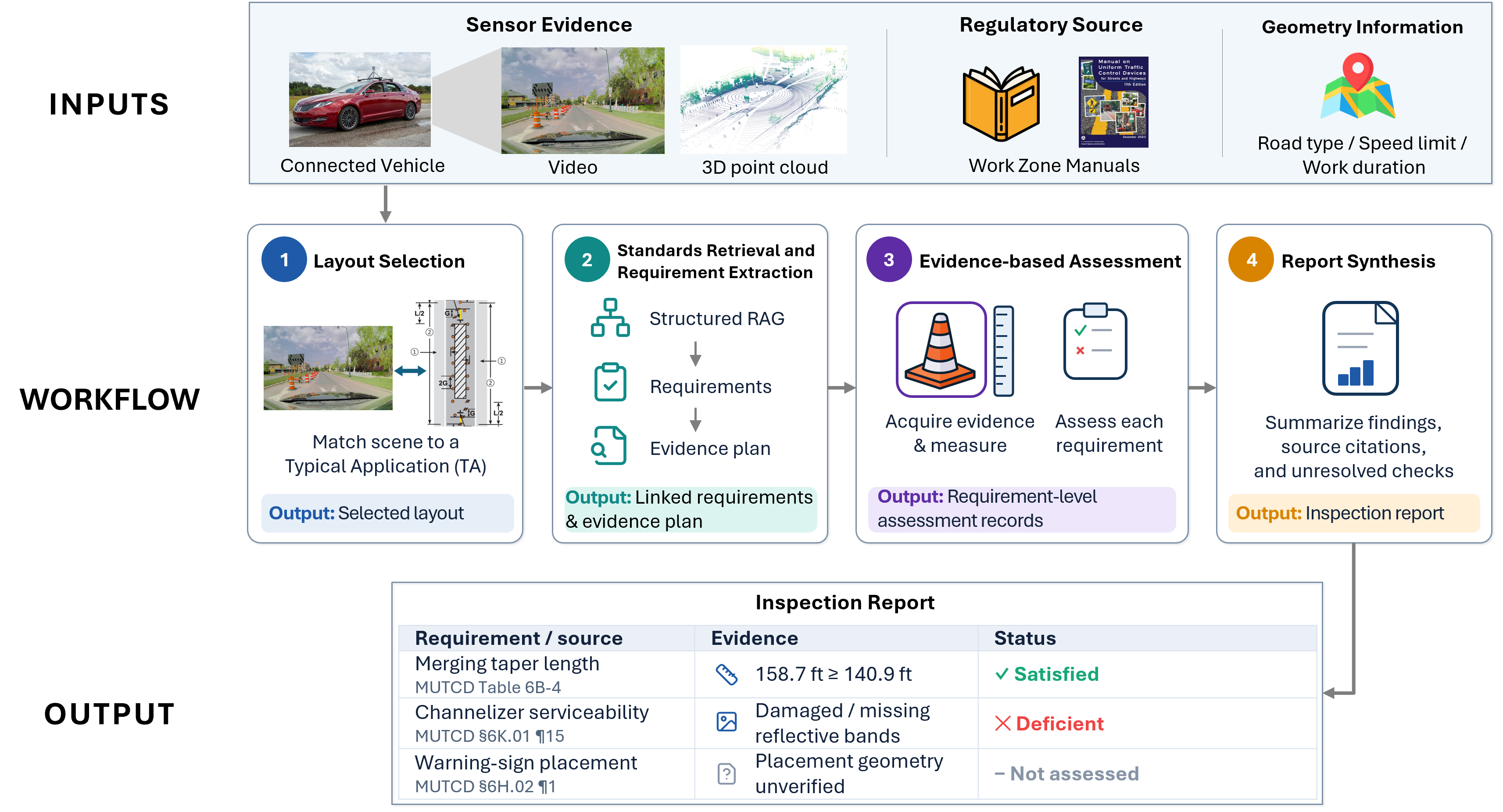}
\par\smallskip
\caption{Four-stage workflow for automated work-zone compliance inspection}\label{fig:workzone-framework}
\end{figure}

Figure~\ref{fig:workzone-framework} shows how the four stages apply to work zones. Roadway and closure characteristics inform layout selection. The source standards for work-zone inspection are set out in two manuals: the Manual on Uniform Traffic Control Devices (MUTCD), 11th Edition, and the Wisconsin Work Zone Field Manual. The selected layout guides the search for applicable provisions in the MUTCD. The agent extracts requirements, links each to its source, and plans the observations or measurements it needs. It then uses vehicle images and LiDAR measurements to reach evidence-backed judgments. The inspection report brings these judgments together with their citations and any remaining evidence gaps.

\subsection*{2.2 Stage 1: Layout Selection}\label{stage-1-layout-selection}

Layout selection classifies the work zone by its traffic-control configuration and identifies the applicable TA for subsequent standards retrieval. The classification uses the available scene facts, including roadway type, traffic direction, lane-closure position, merging or lane-shift arrangements, and the presence of relevant channelizing devices.

The agent searches the MUTCD TA catalogue and compares candidate descriptions and notes with these scene characteristics. It selects a primary applicable TA and identifies supporting cross-references where needed. The output is the selected layout, identified by its TA and documented with the source references and scene characteristics that justify the selection. The selected TA and scene facts are passed to Stage 2 to guide standards retrieval and requirement selection.

\subsection*{2.3 Stage 2: Standards Retrieval and Requirement Extraction}\label{stage-2-regulation-grounded-inspection-planning}

This stage links the manual\textquotesingle s structure and scene conditions to applicable requirements and an evidence acquisition plan for work-zone inspection. It comprises three modules: structured standards retrieval, applicable requirement extraction, and evidence acquisition planning.

\subsubsection*{2.3.1 Structured Standards Retrieval}\label{structured-regulatory-retrieval}

The representation of the manual preserves the MUTCD\textquotesingle s source organization, including sections, TAs, clauses, figure components, tables, notes, and explicit cross-references. The KG connects source units and their relevant relationships, while retained source locators and text spans allow retrieved information to be checked against the manual.

Candidate generation combines three complementary layers. First, a TA-core layer retrieves provisions connected to the selected TA, including relevant components and referenced material. Second, a scene-condition layer activates additional KG candidates using the recorded scene facts and identified components. Third, a gap-retrieval layer searches for potentially relevant provisions beyond the graph-derived candidate set.

For gap retrieval, KG + BM25 uses BM25 lexical matching \citep{robertson1994}, and KG + Dense uses E5 embeddings for semantic matching \citep{wang2022}. Both rank normative atomic provisions, with the two graph layers held fixed. Given reported benefits of combining graph-based methods with lexical or dense retrieval in other question-answering tasks \citep{khan2025,sarmah2024,shen2025}, we evaluate these supplementary retrieval options for work-zone inspection.

The candidate set can be expressed as \(C = C_{\mathrm{TA}} \cup C_{\mathrm{scene}} \cup C_{\mathrm{gap}}\), where \(C_{\mathrm{TA}}\) denotes the TA-core candidates, \(C_{\mathrm{scene}}\) denotes candidates activated by scene conditions, and \(C_{\mathrm{gap}}\) denotes supplementary retrieval results. Candidate retrieval is organized around six inspection domains: lane-closure layout, advance-warning signs, channelization, transition and taper geometry, conditional active devices, and the conditional termination area.

The structure-guided RAG process preserves the relationship between a retrieved provision, its governing context, and the observed work-zone configuration. The graph-based and supplementary retrieval results are passed to the next module, where scene-specific applicability is assessed and recorded. This separation also permits retrieval coverage and requirement-selection quality to be evaluated independently.

\subsubsection*{2.3.2 Applicable Requirement Extraction}\label{applicable-requirement-construction}

The agent converts the candidate pool into atomic requirements that can be assessed separately. For every deterministic KG candidate, it records a structured decision comprising the activation state (established, false, or unknown), whether the candidate represents an independently violable requirement, any duplicate source relationship, the retain-or-exclude action, the decision basis, and the measurement specification. An initial compilation may be followed by a candidate audit, but unresolved KG candidates must receive a decision before the requirement registry is finalized.

For each retained item, the system binds the inspected subject, required relation or condition, threshold where specified, normative modality, applicability conditions, required evidence inputs, and authoritative source locator and span. Mandatory provisions and guidance retain their different normative force. Each requirement receives a run-local key for linking planning, evidence, and conclusions, while the MUTCD locator remains the authoritative citation for the provision in the manual.

When the scene meets a requirement's applicability conditions, the agent retains the requirement and plans the observations or measurements needed for Stage 3. When the scene rules out a requirement, the agent records the reason for exclusion. Stage 3 skips the compliance check, and the Stage 4 report lists the item as inapplicable. When the available scene information is insufficient to determine applicability, the agent records the missing input. If applicability remains unresolved, the report lists the check as \textit{not\_assessed} and identifies the information needed to resolve it.

\subsubsection*{2.3.3 Evidence Acquisition Planning}\label{evidence-acquisition-planning}

For each registered requirement, the agent identifies the observations or measurements needed to support a judgment and checks their availability in the scene data. The planning record distinguishes information already available, information that is only partially available, and acquisition that has not yet been attempted. It specifies the relevant tool family, target objects or frames, required inputs, and the measurement or observation to be returned.

The plan follows the semantics of the requirement. A device-condition check requires visual evidence of the relevant device and its condition. A spacing or taper check requires suitable geometric observations and any inputs needed to instantiate the registered threshold. Observing a device alone does not establish its condition, position, or spacing. The plan records unavailable inputs as outstanding evidence needs. Stage 2 passes two outputs to Stage 3: requirements linked to their source provisions in the manual and an evidence plan specifying what to observe or measure for each requirement.

\subsection*{2.4 Stage 3: Evidence-based Assessment}\label{stage-3-tool-assisted-inspection-and-assessment}

The agent executes the acquisition plan through the available scene-evidence tools. These tools expose accepted object observations, image references, device attributes, and geometric measurements where the sensor data support them. Each returned result is attached to the corresponding requirement key, together with its provenance, such as the frame, object identifier, bounding box, measurement inputs, and validity information. The language model coordinates tool use and interprets returned evidence. Numerical measurements are then obtained through the measurement tools.

Execution is informed by intermediate results. The workflow checks the recorded observations and measurement results against each requirement's evidence needs. It identifies pending visual inspections, measurements, and evidence recording tasks, which guide subsequent tool calls. Before assessment, each required input is recorded as acquired or unresolved, with acquisition failures and missing evidence documented.

The assessment then compares the bound evidence with the registered requirement. For applicable requirements with resolved evidence inputs, the agent assigns \textit{satisfied} when the observed setup shows no clear material deviation and \textit{deficient} when reliable evidence establishes such a deviation. The status \textit{not\_assessed} indicates that required inputs remain unresolved or applicability has not been established. Numeric checks use the registered relation, threshold or formula, units, and required contextual inputs. Qualitative checks cite the observations that support the judgment.

Although acquisition and assessment form one stage in the conceptual framework, evidence recording precedes conclusion formation. Stage 3 produces evidence-backed judgments for the requirements it can assess. Each judgment cites the observation or measurement supporting it. For a check left unassessed, the assessment record identifies the unresolved input or applicability condition. The assessment preserves the distinction between a mandatory requirement and guidance, so that a reported departure is interpreted with the normative force of its source.

\subsection*{2.5 Stage 4: Report Synthesis}\label{stage-4-inspection-report-synthesis}

The final stage converts the structured assessment records into an inspection report, as illustrated by the example output in Figure~\ref{fig:workzone-framework}. The report begins with the scene identifier, selected layout, inspection scope, and a summary of assessed and unassessed requirements. A requirement-level results table presents the inspected condition, normative class, MUTCD source, judgment, and associated issue or evidence references. Detailed evidence records provide the supporting images or image regions, relevant measurements, and the explanation connecting those observations to the conclusion.

Findings concerning the same physical defect are grouped while retaining requirement-level conclusions. Items marked not\_assessed are listed separately with the missing evidence or measurement inputs. Report synthesis preserves the finalized judgments and their links to source standards and evidence.

\section*{3. Data Collection}\label{data-collection}

This section describes the vehicle platforms and data collected at three work zones in Madison and Fitchburg, Wisconsin.

\subsection*{3.1 Vehicle Platforms for Data Collection}\label{vehicle-platform}

\begin{figure}[htbp]
\centering
\includegraphics[width=\linewidth]{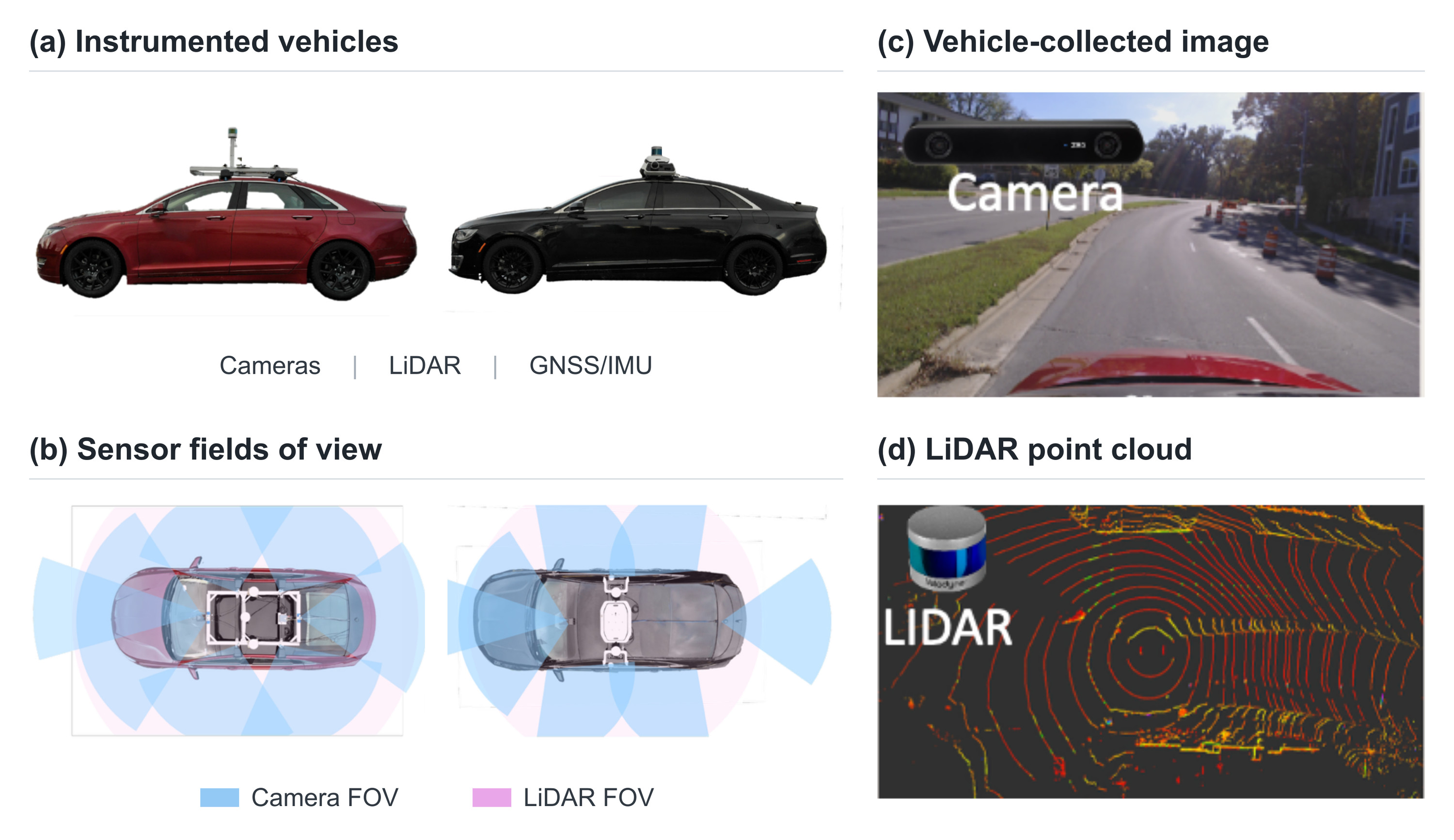}
\caption{Instrumented vehicle platforms and example sensor data: (a) the two Lincoln sedans, (b) camera and LiDAR fields of view (FOVs), (c) a vehicle-collected image, and (d) a LiDAR point cloud.}\label{fig:vehicle-platform}
\end{figure}

The work-zone data were collected using two instrumented Lincoln sedans. As shown in Figure~\ref{fig:vehicle-platform}, each vehicle is equipped with cameras, multi-beam LiDAR, global navigation satellite system (GNSS) receivers, inertial measurement units (IMUs), and onboard computing modules. For visual inspection, the workflow requires images from only a single front-facing camera on each vehicle.

During data collection, the vehicles travelled through the selected work zones in Madison and Fitchburg, Wisconsin. Vehicle-collected images from the front-facing camera (Figure~\ref{fig:vehicle-platform}(c)) capture the appearance, visible condition, and arrangement of channelizing devices, while LiDAR point clouds (Figure~\ref{fig:vehicle-platform}(d)) provide three-dimensional observations for selected spatial measurements. The GNSS receivers and IMUs provide positioning and inertial measurements that support spatial referencing of the observations. The images and LiDAR point clouds were uploaded wirelessly or exported from onboard storage for subsequent processing. Together with the associated calibration, synchronization, and pose metadata, these data form the visual and geometric inputs to the automated work-zone compliance inspection workflow.

\subsection*{3.2 Work-Zone Data}\label{work-zone-data}

Data were collected at one work zone in Fitchburg and two in Madison, Wisconsin. Table~\ref{tab:work-zone-characteristics} summarizes their roadway characteristics and corresponding MUTCD TAs, which provide standard traffic-control layouts for the observed work-zone configurations.

\begin{table}[htbp]
\caption{Locations, traffic-control configurations, corresponding MUTCD TAs, and annual average daily traffic (AADT) of the three work zones.}\label{tab:work-zone-characteristics}
\centering
\begingroup
\small
\setlength{\tabcolsep}{4pt}
\renewcommand{\arraystretch}{1.2}
\begin{tabularx}{\linewidth}{@{}>{\raggedright\arraybackslash}X>{\raggedright\arraybackslash}X>{\raggedright\arraybackslash}X>{\raggedright\arraybackslash}X>{\raggedright\arraybackslash}X>{\raggedright\arraybackslash}X@{}}
\toprule
\textbf{Work zone} & \textbf{Location} & \textbf{Lane configuration} & \textbf{Lane closed} & \textbf{MUTCD TA} & \textbf{AADT} \\
\midrule
01 & Fitchburg & 2 lanes / 2 ways & Left lane & TA-30 & 19,700 \\
02 & Madison & 6 lanes / 2 ways & Right lane & TA-22 & 23,900 \\
03 & Madison & 2 lanes / 2 ways & Opposite lane & TA-19 & 3,700 \\
\bottomrule
\end{tabularx}
\endgroup
\end{table}

\begin{figure}[!htb]
\centering
\includegraphics[width=\linewidth,height=0.75\textheight,keepaspectratio]{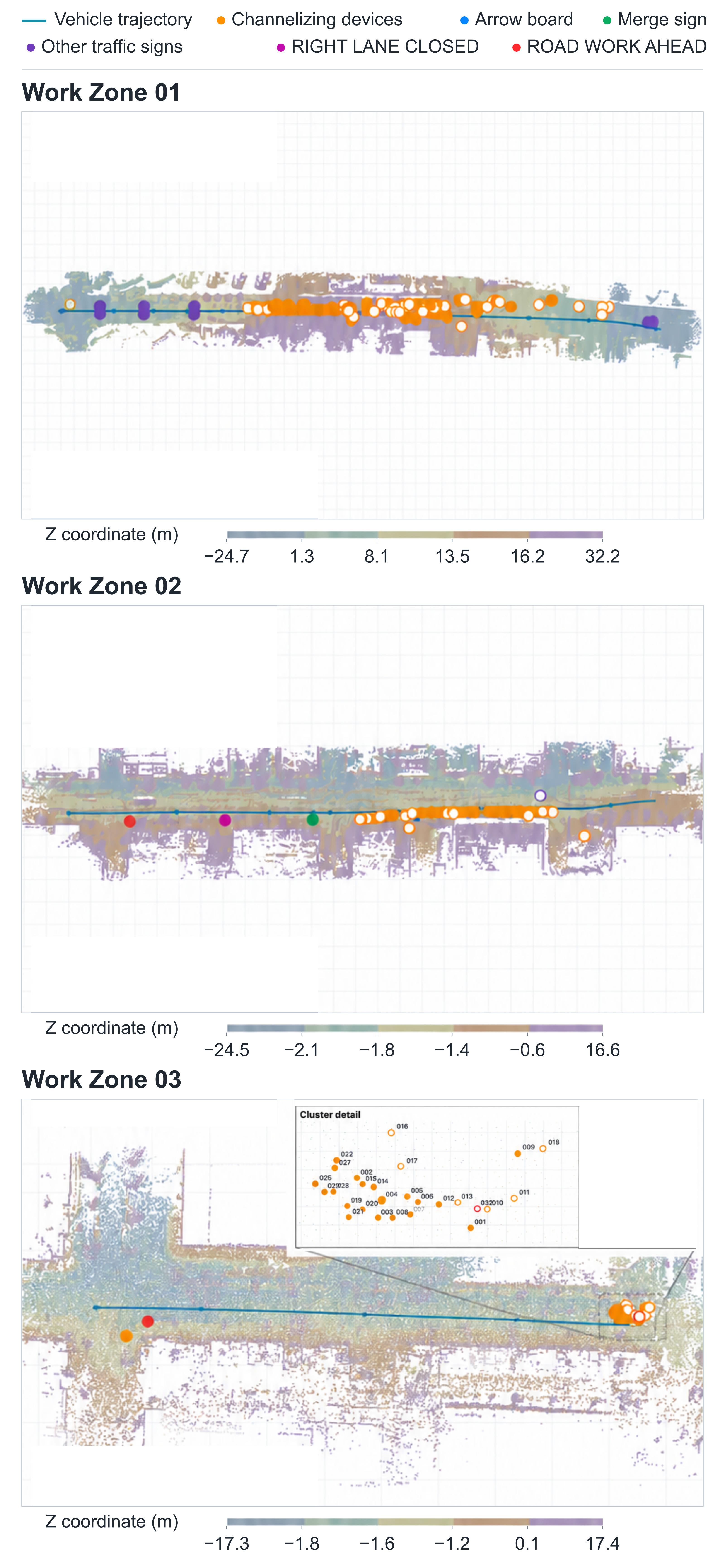}
\caption{Overview of the three work-zone datasets collected in this study.}\label{fig:work-zone-scenes}
\end{figure}

Figure~\ref{fig:work-zone-scenes} presents the collected LiDAR point clouds, vehicle trajectories, and channelizing devices locations. Work Zone 01 includes a merging taper and an arrow board at a left-lane closure. Work Zone 02 combines a right-lane closure with advance-warning signs, a merge sign, and an arrow board. Work Zone 03 has an opposing-lane closure with a cluster of channelizing devices, shown in the inset.

\section*{\texorpdfstring{4 Experiments }{4 Experiments }}\label{experiments}

\subsection*{4.1 Experimental Design}\label{experimental-design}

The experiments evaluate two aspects of the workflow: standards retrieval and requirement extraction (RQ1), and evidence-based inspection and assessment (RQ2). The first evaluation compares five configurations across three work zones and five models, giving 75 evaluations. The second uses assessment coverage and case-level verification to examine the links among requirements, source standards, visual and geometric evidence, and judgments in the three work zones. The model configurations are listed in Table~\ref{tab:model-settings}.

\begin{table}[htbp]
\centering
\small
\caption{Configured models used in the retrieval and requirement-extraction evaluation.}\label{tab:model-settings}
\begin{tabularx}{\linewidth}{@{}lX@{}}
\toprule
Model & Configuration \\
\midrule
Luna & GPT-5.6 Luna configuration \citep{openai2026gpt56} \\
GPT-4.1 & GPT-4.1 configuration \citep{openai2025gpt41} \\
Sol & GPT-5.6 Sol configuration \citep{openai2026gpt56} \\
Astra & GPT-6 Astra configuration \citep{openai2026astra} \\
Qwen & Qwen3-VL-32B Thinking \citep{bai2025qwen3vl} with 4-bit quantization \\
\bottomrule
\end{tabularx}
\end{table}

The configuration comparison examines the shared structure-guided workflow and the effect of supplementary gap retrieval. KG + BM25 and KG + Dense combine the TA-core and scene-condition graph layers with structured requirement registration and either BM25 or E5-large-v2 gap retrieval \citep{wang2022}. KG only uses the graph layers and structured registration. BM25 only and Dense only use standalone retrieval followed by free-form requirement registration. The structure-guided configurations incorporate candidate review. Within each model--scene comparison, the scene context, selected MUTCD TA, inspection domains, source index, and scoring reference are held fixed.

The fixed reference sets contain 15, 14, and 16 items for Work Zones 01, 02, and 03, respectively. All three sets were manually verified against the MUTCD before evaluation and cover the six inspection domains defined in \hyperref[structured-regulatory-retrieval]{Section 2.3.1}.

Candidate recall is the proportion of reference items whose source standards appear in the retrieved candidate pool. The registered count records the number of requirements produced, and the matched count records one-to-one matches to the fixed reference set using correspondence between cited manual provisions, normative modality, and requirement-text similarity. Final reference coverage, equivalent to requirement recall, is the matched count divided by the reference count. These quantities describe the output size, its correspondence with the reference set, and coverage of the common checklist.

Candidate recall is pooled over the 45 scene-specific reference items, with the common candidate coverage across models counted once. Registered and matched counts are pooled across the 15 model--scene evaluations for each configuration. Final reference coverage uses the same denominator of 225 for every configuration, corresponding to the 45 reference items evaluated under five models. Scene-level denominators are 75, 70, and 80 for Work Zones 01, 02, and 03, respectively. Model-level KG + Dense results are presented in Table~\ref{tab:kg-dense-model-results}.

For the report evaluation, GPT-5.6 Luna was used for evidence acquisition, assessment, and report synthesis in the three work-zone case studies. Assessment coverage is the proportion of applicable entries assigned \textit{satisfied} or \textit{deficient}. Inapplicable entries are counted separately. Across all three work zones, the assessment criteria and inspection judgments were manually reviewed against the relevant MUTCD provisions and recorded field evidence to assess judgment correctness. Case-report inputs include vehicle-collected images, geometric tool results, and reviewed component observations. The human-confirmed condition findings for two cones in Work Zone 01 are supplied inspection evidence, whose links to maintenance requirements are examined in the report analysis.

\FloatBarrier
\subsection*{4.2 Results}

\subsubsection*{4.2.1 Standards Retrieval and Requirement Extraction}
\label{regulatory-retrieval-and-requirement-construction-results}
\label{sec:wz-regulatory-results}

KG + Dense achieves the highest final reference coverage among the five configurations (Table~\ref{tab:workflow-configurations}). All three structure-guided configurations substantially outperform the standalone retrieval baselines in both candidate recall and final reference coverage. This pattern supports linking the manual's structure with scene-dependent requirement extraction to recover more applicable inspection requirements. The following analyses examine the consistency of these results across work zones, models, and aggregation choices.

\begin{table}[htbp]
\centering
\small
\setlength{\tabcolsep}{3.5pt}
\caption{Candidate retrieval and final requirement coverage across the five configurations. Registered and matched counts are pooled across five models and three work zones.}
\label{tab:workflow-configurations}
\label{tab:two-workflows-controls}
\begin{tabular}{@{}lrrrr@{}}
\toprule
Configuration & \shortstack{Candidate\\recall (\%)} & \shortstack{Registered\\requirements} & \shortstack{Matched\\references} & \shortstack{Final reference\\coverage (\%)} \\
\midrule
KG + BM25 & 86.7 & 280 & 136 & 60.4 \\
KG + Dense & 86.7 & 311 & 149 & \textbf{66.2} \\
KG only & 86.7 & 236 & 137 & 60.9 \\
\midrule
BM25 only & 15.6 & 50 & 21 & 9.3 \\
Dense only & 26.7 & 57 & 37 & 16.4 \\
\bottomrule
\end{tabular}
\end{table}

The three structure-guided configurations have the same candidate recall, while their final coverage differs after requirement extraction. KG only captures most of the coverage gain over the standalone baselines, and supplementary Dense retrieval further improves the final coverage. The BM25 configuration performs slightly below KG only in the pooled comparison. These results place the main benefit in the shared retrieval and requirement-extraction workflow, with supplementary Dense retrieval helping recover additional reference requirements.

\FloatBarrier

\phantomsection\label{sensitivity-analysis}

\begingroup
\setlength{\intextsep}{6pt}

At the scene level, KG + Dense maintains the highest final reference coverage in each work zone (Table~\ref{tab:two-workflows-primary}). Its improvement over KG only is present in all three scenes, while the BM25 configuration falls below KG only in Work Zone 03. All three structure-guided configurations achieve higher coverage than the standalone retrieval baselines in each work zone.

\begin{table}[H]
\centering
\small
\setlength{\tabcolsep}{3.5pt}
\caption{Registered requirements, reference matches, and final reference coverage for the five configurations in each work zone, pooled across five models.}
\label{tab:two-workflows-primary}
\begin{tabular}{@{}llrrr@{}}
\toprule
Work zone & Configuration & \shortstack{Registered\\requirements} & \shortstack{Matched\\references} & \shortstack{Final reference\\coverage (\%)} \\
\midrule
01 & KG only & 85 & 58 & 77.3 \\
 & KG + BM25 & 103 & 59 & 78.7 \\
 & KG + Dense & 98 & 61 & \textbf{81.3} \\
\addlinespace[2pt]
 & BM25 only & 15 & 8 & 10.7 \\
 & Dense only & 20 & 14 & 18.7 \\
\midrule
02 & KG only & 83 & 43 & 61.4 \\
 & KG + BM25 & 89 & 45 & 64.3 \\
 & KG + Dense & 127 & 49 & \textbf{70.0} \\
\addlinespace[2pt]
 & BM25 only & 19 & 9 & 12.9 \\
 & Dense only & 21 & 14 & 20.0 \\
\midrule
03 & KG only & 68 & 36 & 45.0 \\
 & KG + BM25 & 88 & 32 & 40.0 \\
 & KG + Dense & 86 & 39 & \textbf{48.8} \\
\addlinespace[2pt]
 & BM25 only & 16 & 4 & 5.0 \\
 & Dense only & 16 & 9 & 11.3 \\
\bottomrule
\end{tabular}
\par\smallskip
\begin{minipage}{\linewidth}
\footnotesize
Final reference coverage uses 75, 70, and 80 reference evaluations for Work Zones 01, 02, and 03, respectively. These totals correspond to 15, 14, and 16 reference items evaluated under five models.
\end{minipage}
\end{table}

KG + BM25 and KG + Dense each outperform their corresponding standalone baseline in all 15 matched model--scene comparisons. This consistent coverage gain supports the shared retrieval and requirement-extraction design across the evaluated models and work zones. Using the model configurations listed in Table~\ref{tab:model-settings}, Table~\ref{tab:kg-dense-model-results} breaks down the pooled KG + Dense result in Table~\ref{tab:workflow-configurations} by model and work zone. GPT-6 Astra achieves the highest overall coverage. These results suggest that more capable reasoning models can improve requirement extraction within the same workflow.

\begin{table}[H]
\centering
\small
\setlength{\tabcolsep}{3pt}
\caption{Final reference coverage (\%) of KG + Dense by model and work zone.}\label{tab:kg-dense-model-results}
\begin{tabularx}{\linewidth}{@{}Xrrrr@{}}
\toprule
Model & \shortstack{Work\\Zone 01} & \shortstack{Work\\Zone 02} & \shortstack{Work\\Zone 03} & \shortstack{Overall\\(pooled)} \\
\midrule
GPT-5.6 Luna & 86.7 & \textbf{78.6} & 43.8 & 68.9 \\
GPT-4.1 & 60.0 & 71.4 & 25.0 & 51.1 \\
GPT-5.6 Sol & 86.7 & 71.4 & \textbf{68.8} & 75.6 \\
GPT-6 Astra & \textbf{100.0} & \textbf{78.6} & \textbf{68.8} & \textbf{82.2} \\
Qwen3-VL-32B Thinking & 73.3 & 50.0 & 37.5 & 53.3 \\
\bottomrule
\end{tabularx}
\par\smallskip
\begin{minipage}{\linewidth}
\footnotesize
Bold indicates the highest coverage in each column, including ties.
\end{minipage}
\end{table}

Finally, the sensitivity analysis varies the aggregation weights and the models or work zones included in the comparison (Table~\ref{tab:workflow-sensitivity}). Equal weighting averages coverage across model--scene evaluations, while leave-one-out analyses exclude each model or work zone in turn. KG + Dense maintains higher final reference coverage than KG + BM25 across these analyses and the evaluated model subset, supporting the consistency of the observed improvement.

\begin{table}[H]
\centering
\small
\caption{Sensitivity of final reference coverage to aggregation and model or scene composition. Values are KG + Dense minus KG + BM25, in percentage points.}
\label{tab:workflow-sensitivity}
\begin{tabular*}{\linewidth}{@{\extracolsep{\fill}}lr@{}}
\toprule
Analysis & Final reference coverage \\
\midrule
All evaluations, pooled counts & +5.8 \\
Equal weight per evaluation & +5.7 \\
Leave one model out & +2.2 to +7.8 \\
Leave one work zone out & +4.1 to +7.3 \\
GPT-4.1, Sol, and Astra & +1.5 \\
\bottomrule
\end{tabular*}
\end{table}

\FloatBarrier
\endgroup

\subsubsection*{4.2.2 Evidence-based Inspection and Assessment}\label{evidence-acquisition-and-system-level-results}

The workflow completes most applicable assessments in all three work zones, with full assessment coverage in Work Zone 02 (Table~\ref{tab:wz-assessment-outcomes}). The following case analyses examine how visual evidence and geometric measurements support these judgments and identify the additional evidence needed for the remaining checks.

\begin{table}[htbp]
\centering
\small
\setlength{\tabcolsep}{3pt}
\renewcommand{\arraystretch}{1.2}
\caption{Judgments, applicability decisions, and assessment coverage across the three work zones. The two deficient entries in Work Zone 02 reflect the same taper-length shortfall.}\label{tab:wz-assessment-outcomes}
\begin{tabular}{@{}lrrrrrr@{}}
\toprule
\textbf{Work zone} & \textbf{Entries} & \textit{satisfied} & \textit{deficient} & \textit{not\_assessed} & \textbf{Inapplicable} & \shortstack{\textbf{Coverage}\\\textbf{(\%)}} \\
\midrule
01 & 19 & 16 & 2 & 1 & 0 & 94.7 \\
02 & 13 & 9 & 2 & 0 & 2 & 100.0 \\
03 & 11 & 9 & 0 & 2 & 0 & 81.8 \\
\bottomrule
\end{tabular}
\par\smallskip
\begin{minipage}{\linewidth}
\footnotesize
\end{minipage}
\end{table}

In Work Zone 01, the maintenance requirements in MUTCD Section 6K.01, paragraphs 14 and 15, direct attention to device condition and serviceability. Reviewed images of two cones show substantial retroreflective-band loss and peeling. The report links this shared condition evidence to both maintenance provisions and records two \textit{deficient} judgments. Geometric tools also support checks under MUTCD Tables 6B-1 and 6B-4, with the channelizer-spacing inspection covering 30 adjacent pairs. Advance-warning sign spacings of 270.8, 249.8, and 219.4 ft exceed the registered 100-ft recommendation. The measured taper length of 158.7 ft exceeds the 140.9-ft minimum calculated from a 9.39-ft lane width and a 30-mph speed input. The warning-sign placement requirement in Section 6H.02, paragraph 1, remains \textit{not\_assessed} because its placement geometry is unresolved.

In Work Zone 02, sequential images show ROAD WORK AHEAD, RIGHT LANE CLOSED AHEAD, and the right-side merge sign in the order specified by the selected MUTCD TA-22 arrangement and Section 6H.02, paragraph 2. Spatial measurements link these observations to the sign-spacing check in Table 6B-1, with distances of 284.3 and 258.3 ft against the 100-ft recommendation. For channelizer spacing under Section 6K.01, paragraph 4, the maximum measured gap among the 17 adjacent pairs was 12.57 m, below the 50-ft (15.24-m) limit. Device-condition inspection reviews 164 channelizer observations, with at least one clear view available for each of 25 reliably associated multi-frame objects.

The measured taper length was 41.02 m, which was 3.54 m (7.95\%) below the calculated target of 44.56 m. Table~\ref{tab:wz-assessment-outcomes} therefore records both taper-related checks as \textit{deficient}. Applicability review also excludes two conditional provisions. The 50--100-ft taper provision concerns alternating two-way traffic on a single lane, while this work zone has a same-direction lane closure. The downstream-taper provision applies when such a taper is provided, and the recorded device sequence ends at the work boundary without a downstream taper.

In Work Zone 03, temporal images show the opposing-direction path closed and the vehicle's travel direction open along the channelized boundary, supporting the \textit{satisfied} judgment for the MUTCD TA-19 directional-detour arrangement. The channelizer-spacing tool evaluates the observed series against the 40-ft tangent-spacing threshold in Section 6K.01, paragraph 4, using the 20-mph scene input. Two requirements remain \textit{not\_assessed}. Completing the Table 6B-1 warning-sign spacing check requires stable positions for successive independent signs. Completing the drum-characteristics check in Section 6K.06, paragraph 1, requires device-specific dimensions, material, and marking evidence in addition to the available images.

\begin{figure}[H]
\centering
\includegraphics[width=\linewidth,height=0.6\textheight,keepaspectratio]{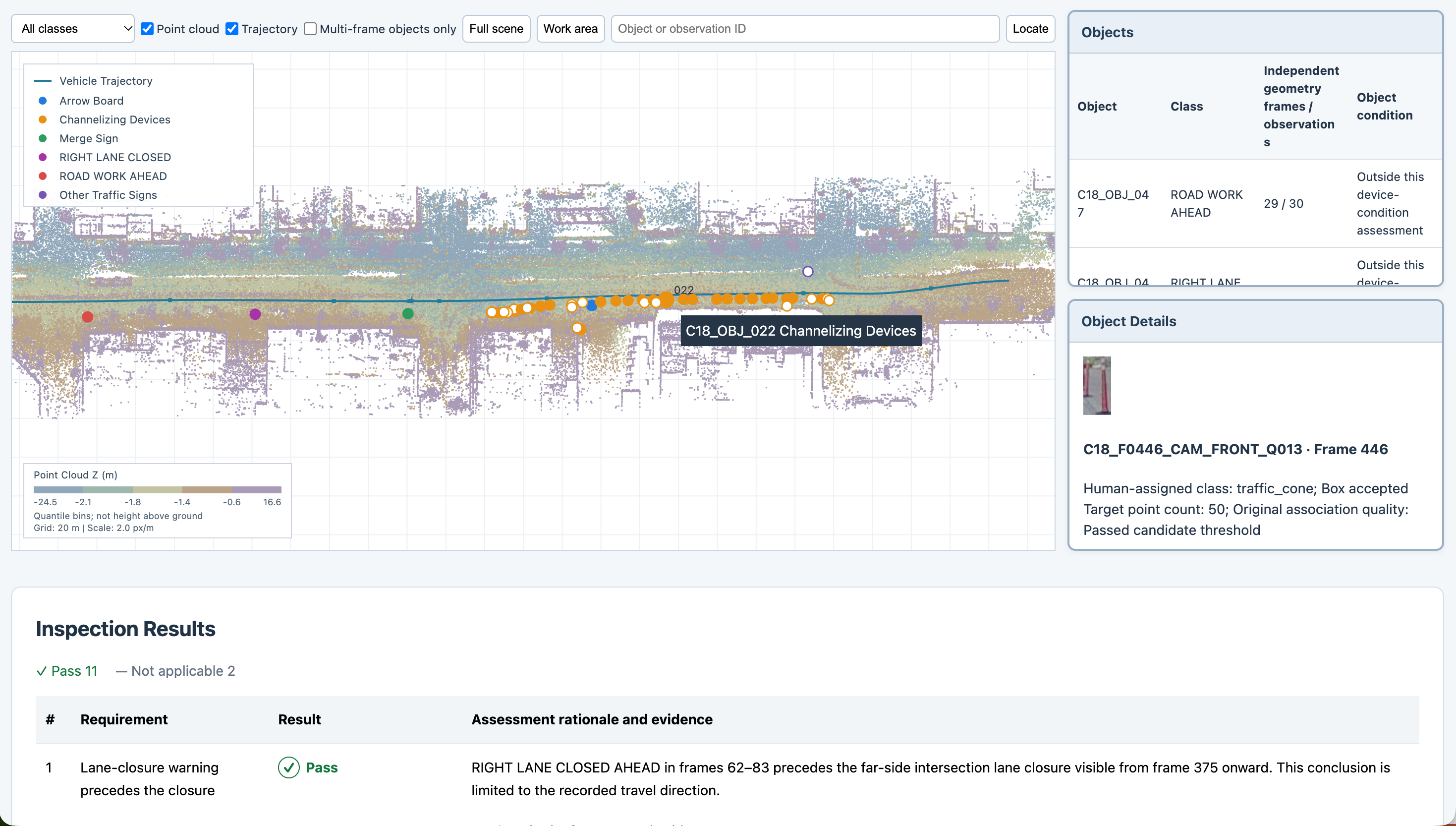}
\par\smallskip
\caption{Interactive interface for reviewing inspection results and supporting object observations in Work Zone 02.}\label{fig:work-zone-data-interface}
\end{figure}

Figure~\ref{fig:work-zone-data-interface} shows the interactive interface used to review the inspection results for Work Zone 02. The main view combines LiDAR point clouds, the vehicle trajectory, and markers for channelizing devices, with colours indicating device classes. Clicking a marker displays the associated vehicle-collected images and analysis of the selected object in the side panels. Class filters and object search support review of individual devices in their spatial context. The inspection results table below presents judgments for each requirement, together with the assessment rationale and supporting evidence.

\FloatBarrier

\section*{5. Conclusions and Future Work}\label{conclusions-and-future-work}

Automating work-zone inspection could reduce the manual effort required for field checks and limit inspectors’ exposure to live traffic. To this end, we developed a standards-guided agentic framework that uses connected vehicle data in four stages: layout selection, standards retrieval and requirement extraction, evidence-based assessment, and report synthesis. The agent first identifies the work-zone layout from the vehicle observations and uses that layout to retrieve relevant sections of the manual. It then determines which inspection requirements apply and whether the available images and measurements are sufficient to assess each one. The final report links each judgment to the corresponding requirement in the manual and the evidence supporting it. For checks that remain unassessed, the report identifies the missing evidence.

Across the three work zones, retrieval using the structured KG alone located the manual provisions for 39 of 45 reference requirements (86.7\% candidate recall), outperforming standalone keyword search by 71.1 percentage points and standalone semantic search by 60.0 percentage points. After requirement extraction, the workflow combining graph and semantic retrieval achieved the highest final reference coverage across five models (66.2\%). The four-stage workflow linked the resulting inspection judgments to the manual and the vehicle observations and identified checks that needed further evidence.

Future work will examine how to keep the system's inspection requirements and evidence tools up to date as manuals and field practices change. We will also study when inspectors should take over a check and what evidence they need to review an uncertain measurement or correct a judgment. In the longer term, field robots could support inspectors in real-time work-zone monitoring and maintenance.

\section*{Disclosure Statement}

The authors report no potential conflict of interest.

\renewcommand{\bibsection}{\section*{References}\label{references}}

\end{document}